\documentclass[letterpaper,conference]{IEEEtran}
\IEEEoverridecommandlockouts
\usepackage[T1]{fontenc}

\usepackage{cite}
\usepackage{amsmath,amssymb}
\usepackage{graphicx}
\usepackage{booktabs}
\usepackage{array}
\usepackage{multirow}
\usepackage{url}
\usepackage{xcolor}
\usepackage{microtype}
\usepackage{placeins}
\input{styles/conference_compatibility.sty}
\usepackage{soul}
\renewcommand{\hl}[1]{#1}
\graphicspath{{figures/}}
\newcommand{\method}{VC-SAM2-UNet}
\begin{document}

\title{\fontsize{16}{18}\selectfont\bfseries
\method{}: View-Conditioned SAM2-UNet for Multi-Label
Fetal Cardiac Ultrasound Segmentation}

\author{%
    \IEEEauthorblockN{%
        Ziqi Zhao\textsuperscript{\ensuremath{\dagger}},
        Zhenghao Jiang\textsuperscript{\ensuremath{\dagger}},
        Camilla Fazi, and
        Netzahualcoyotl Hernandez-Cruz\textsuperscript{*}%
    }%
   \thanks{This work was supported by the Research Development Fund Grant
    No. RDF-25-01-076.}%
    \thanks{Ziqi Zhao, Zhenghao Jiang, and Netzahualcoyotl Hernandez-Cruz
    are with the Academy of Artificial Intelligence and Advanced Technology,
    Xi'an Jiaotong-Liverpool University, Suzhou, 215400, China
    (e-mails: Ziqi.Zhao23@student.xjtlu.edu.cn;
    Zhenghao.Jiang23@student.xjtlu.edu.cn;
    n.hernandezcruz@xjtlu.edu.cn).}%
    \thanks{Camilla Fazi is with the Department of Neurosciences, Psychology,
    Drug Research and Child Health, University of Florence, 50139, Florence,
    Italy, and the Division of Neonatology, Careggi University Hospital of
    Florence, 50134, Florence, Italy (e-mail: camilla.fazi@unifi.it).}%
    \thanks{\textsuperscript{\ensuremath{\dagger}}Ziqi Zhao and
    Zhenghao Jiang contributed equally.}%
    \thanks{*Corresponding author: Netzahualcoyotl Hernandez-Cruz.}%
}

\maketitle
\setlength{\parskip}{1pt plus 0.5pt minus 0.5pt}

\begin{abstract}
Reliable interpretation of fetal echocardiography depends on specialists accurately identifying cardiac anatomy across standard ultrasound views, often under time pressure and with varying levels of operator skill. Automated segmentation could help standardize this process, enabling faster, more consistent assessment regardless of operator experience. Existing methods operate purely on geometric shape features, without incorporating view-aware information and ignoring perspective variations. To address this limitation, we developed \method{}, a method consisting of two components: Metadata-FiLM, based on Feature-wise Linear Modulation (FiLM), which injects a four-way view prior into hierarchical features via zero-initialized residual modulation, and Global Selective Dual-Path Bidirectional Feature Pyramid Network (BiFPN), which fuses multiscale, selective hierarchical features. We evaluated \method{} on a dataset consisting of $893$ images split into $70\%/10\%/20\%$: $625$ for training, $89$ for validation, and $179$ for testing. \method{} achieved a Dice Score of $0.8214$, representing a $3.06\%$ improvement over the baseline SAM2-UNet. Results show that view context supplies an efficient anatomical prior for multi-view fetal cardiac segmentation, with feature modulation delivering the main stable gain and multiscale fusion offering complementary refinement. 
\end{abstract}


\noindent\textbf{\textit{Clinical relevance---} \method{} may support AI-assisted prenatal cardiac screening by improving anatomical identification through anatomy delineation across standard ultrasound views and reducing operator-dependent variability.}

\section{Introduction}
Fetal cardiac ultrasound is the primary tool for fetal heart screening. Yet, reliable interpretation depends on specialists accurately identifying anatomy across multiple standard ultrasound views, often under time pressure and with varying levels of operator skill. Standard views of the heart include, Situs, four-chamber view (4CHV), left- and right-ventricular outflow tracts (LVOT and RVOT), and three-vessel-trachea view (3VTV) \cite{carvalho2023,Pateye101263}. Each view exposes a characteristic subset and arrangement of cardiac anatomy. Segmentation methods must therefore consider weak boundaries, speckle, and subtle structures while accounting for targets that may be absent or visually altered across views due to ultrasound artifacts such as speckle noise \cite{https://doi.org/10.1002/uog.27886,https://doi.org/10.1002/uog.26499,HERNANDEZCRUZ2024100075}. This raises the question of whether a single model can generalize across views, rather than requiring a separate model for each view.

A shared segmenter is attractive because it reuses data and parameters across views. Without an explicit view prior, however, it must infer the standard view and delineate the corresponding cardiac structures within a shared feature space. This requires the model to jointly address standard-view recognition and multi-label anatomical segmentation, which can lead to cross-view semantic confusion. Existing fetal ultrasound methods address view recognition, quality assessment, detection, and segmentation \cite{prenatal_outcome1,nurmaini2021,li2024fhusp,taksoee2024,liang2024,yan2024}. In contrast, medical adaptations of foundation methods improve domain transfer \cite{ma2024,xiong2024}. The standard-view identity available during acquisition nevertheless remains underused as a direct prior for shared multi-label segmentation.

To address this gap, we investigate whether standard-view identity can serve as an explicit anatomical context for a shared segmenter, thereby reducing cross-view ambiguity without requiring separate view-specific methods. We further examine which component drives the performance gain and whether automatically predicted view context can preserve the benefit at inference.

In this paper, we introduce \method{} (View-Conditioned SAM2-UNet for Multi-Label Fetal Cardiac Ultrasound Segmentation), a view-conditioned segmentation method that \hl{extends SAM2-UNet to enable the injection of} a four-way view prior into hierarchical features through zero-initialized residual Metadata Feature-wise Linear Modulation (FiLM), followed by selective multiscale fusion. Our contributions are:

\begin{itemize}
    \item Metadata-FiLM, a lightweight conditioning component that injects cardiac-view identity as an anatomical prior into a shared four-view segmentation method.
    \item Global selective Bidirectional Feature Pyramid Network (BiFPN), a classifier-routed inference component, that validates the performance gain through same-dataset comparisons and controlled context modes, that connects the attainable gain under accurate context to a deployable setting.
\end{itemize}

\begin{figure*}[!t]
  \centering
  \includegraphics[trim=0 14pt 0 0,clip,width=\textwidth]{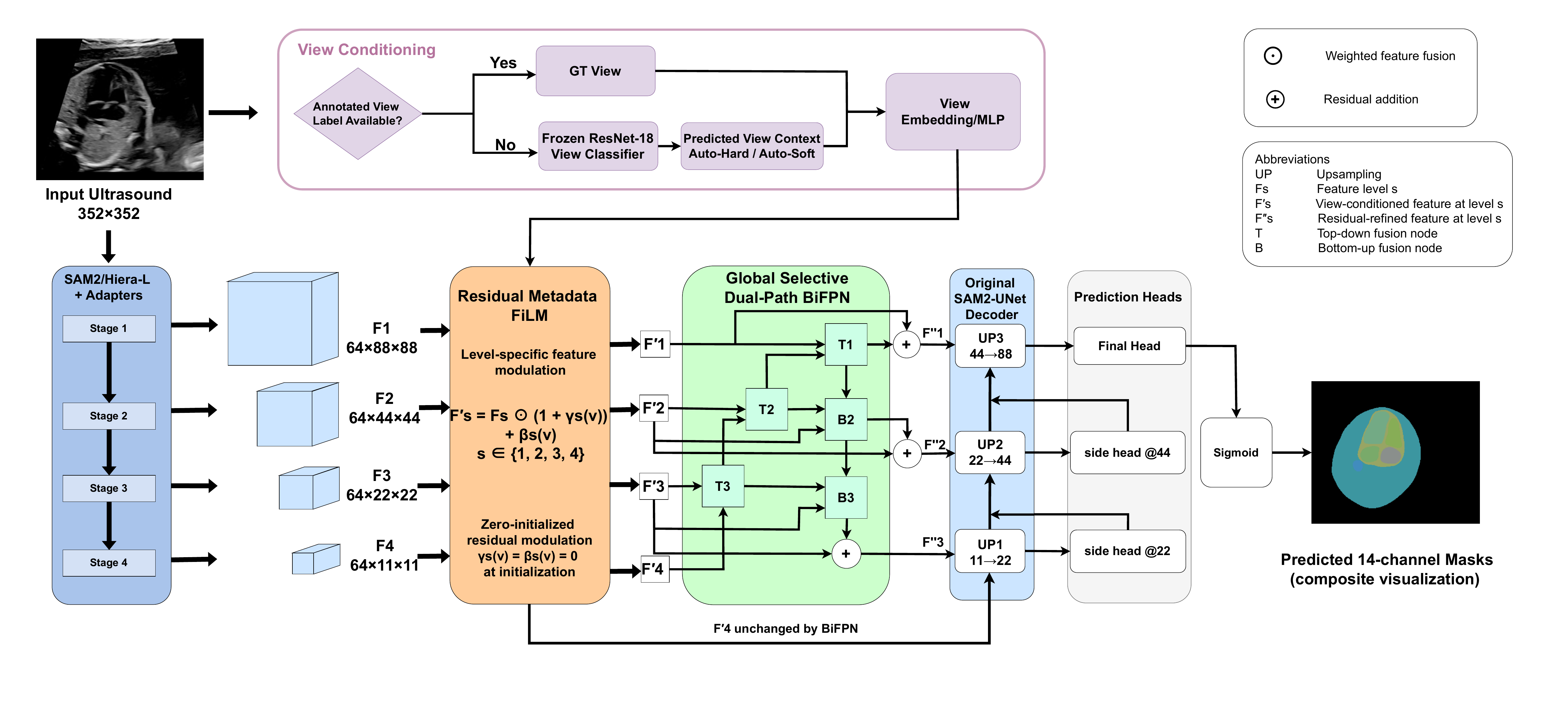}
  \caption{Overview of \method{} architecture, built on a SAM2/Hiera-L backbone with two additional components: Residual Metadata-FiLM and a Global Selective Dual-Path BiFPN. A frozen ResNet-18 view classifier produces a view context that conditions the encoder's multiscale features via zero-initialized residual FiLM. The conditioned features (F) are then fused top-down (T) and bottom-up (B) by the selective BiFPN and decoded by the original SAM2-UNet decoder via upsampling (UP), producing 14-channel sigmoid masks. Two auxiliary side heads support training only.}
  \label{fig:architecture}
\end{figure*}

\section{Related Work}
Fetal echocardiography automation has established two complementary needs: recognizing the acquired standard view and delineating the fetal heart's anatomy \cite{prenatal_outcome1}. Existing methods combine view recognition with segmentation \cite{nurmaini2021}, jointly recognize views and detect key structures \cite{li2024fhusp}, and connect segmentation with acquisition quality \cite{taksoee2024}. Other view-specific methods also provide detailed supervision for anatomical structures \cite{liang2024,yan2024,10239175}. These designs are valuable for view-specific analysis, restricted structure sets, detection, or coupled quality assessment; however, they are not designed to test how view identity should guide a shared multi-label segmenter across different standard views. This opens the question of whether a known standard view can guide shared segmentation without requiring separate view-specific methods.

Answering this question requires a segmentation backbone that supports a shared, multi-label method in the first place. For example, U-Net and nnU-Net established widely used task-specific medical segmentation frameworks \cite{ronneberger2015,isensee2021}, whereas SAM and SAM-2 introduced large-scale promptable segmentation pretraining \cite{kirillov2023,ravi2024}. Medical adaptations such as MedSAM and SAM2-UNet transferred these representations to biomedical image segmentation \cite{ma2024,xiong2024}. For example, the method SAMCarries refines pseudo-labels with SAM to strengthen semi-supervised supervision \cite{keuth2024samcarries}, whereas EchoONE uses one model across multiple echocardiographic views \cite{hu2025echoone}. BUSSAM adapts promptable segmentation to breast ultrasound \cite{tu2024bussam}, and De-LightSAM targets lightweight, modality-decoupled, generalizable medical segmentation \cite{xu2024delightsam}. Together, these methods advance supervision, multi-view modeling, ultrasound adaptation, and efficiency. Yet, their designs leave a research gap regarding how explicit standard-view identity should be modulated in a shared four-view fetal cardiac segmenter.

Addressing this gap requires two complementary capabilities: explicit feature conditioning and multiscale feature aggregation. For example, the Metadata-FiLM method has shown promising results, providing hierarchical, feature-wise affine conditioning and selective fusion that integrates the resulting multiscale features \cite{perez2018}, while the methods FPN and BiFPN can aggregate scale-specific evidence \cite{lin2017,tan2020}. These observations motivate our hypothesis that explicit standard-view identity can serve as a lightweight anatomical prior, guiding hierarchical feature modulation before multiscale fusion to improve shared multi-view fetal cardiac segmentation.

\section{Method}
To test our hypothesis, we developed \method{} \hl{by adapting FiLM and BiFPN to cardiac-view conditioning within the SAM2-UNet hierarchy, resulting in Residual Metadata-FiLM and Global Selective Dual-Path BiFPN.}

As shown in Figure~\ref{fig:architecture}, the Residual Metadata-FiLM component relies on two simultaneous processes: View Conditioning and SAM2/Hiera-L. In the former, we obtain the supplied cardiac-view context for each input image from a frozen ResNet-18 view classifier, which outputs either an argmax label (Auto-Hard) or a four-way probability vector (Auto-Soft). A view embedding and MLP transform the supplied context into the parameters used for feature modulation. In the SAM2/Hiera-L encoder with trainable adapters and receptive-field blocks produces four 64-channel hierarchical feature tensors, denoted $F_{4}$, $F_{3}$, $F_{2}$, and $F_{1}$. Metadata-FiLM applies zero-initialized residual modulation to hierarchical feature tensors using a four-way view representation. The Global Selective Dual-Path BiFPN component relies on three sequential steps: First, it integrates the conditioned tensors via top-down and bottom-up paths using learned normalized weights. Then, a U-Net-like decoder progressively upsamples these features. Its final head produces $14$ independent sigmoid channels rather than a softmax, allowing structures to be absent from a view and accommodating the partially annotated label space.

\subsection{RMF: Residual Metadata-FiLM}
We adapt FiLM \cite{perez2018} to use cardiac-view context as conditioning information for the four-level SAM2-UNet hierarchy. Let $v\in\mathbb{R}^{4}$ denote either a one-hot standard-view label or a four-class view-probability vector. The value of $v$ depends on the context mode: Ground Truth (GT) View, Auto-Hard, or Auto-Soft. The GT View and Auto-Hard use a one-hot vector, while Auto-Soft uses the four-class probability vector. A separate projection head is assigned to each feature level $s\in\{1,2,3,4\}$ to generate channel-wise parameters $\gamma_s(v)$ and $\beta_s(v)$. Here, $\gamma_s(v)$ controls the channel-wise multiplicative adjustment, while $\beta_s(v)$ provides a channel-wise additive shift. For each feature level $s$, the corresponding projection head generates $\gamma_s(v)$ and $\beta_s(v)$ specifically for modulating $F_s$. This level-specific design allows the same view context to modulate high-resolution spatial features and lower-resolution anatomical features differently, because each feature level receives independently learned modulation parameters.

Instead of directly replacing the feature scale as in a conventional affine transformation, we introduce the following residual parameterization:
\begin{equation}
F'_s
=
F_s\odot\left(1+\gamma_s(v)\right)+\beta_s(v),
\qquad s\in\{1,2,3,4\}
\label{eq:film}
\end{equation}
Where $F_s$ is the original feature tensor at feature level $s$, while
$F'_s$ is the corresponding view-conditioned feature.
The parameter $\gamma_s(v)$ controls channel-wise scaling, whereas
$\beta_s(v)$ controls channel-wise shifting.The output layers of the four level-specific projection heads are zero-initialized, so $\gamma_s(v)=\beta_s(v)=0$ and therefore $F'_s=F_s$ at the start of training. This residual initialization preserves the pretrained shared representation initially and allows the model to learn view-dependent corrections progressively.

\subsection{GSDB: Global Selective Dual-Path BiFPN}
We adapt the weighted feature fusion principle of the BiFPN (Bidirectional Feature Pyramid Network) \cite{tan2020} to the four view-conditioned feature levels of SAM2-UNet. Rather than inserting the original detection neck, we construct a compact five-node graph containing three top-down nodes, $T_1$, $T_2$, and $T_3$, and two bottom-up nodes, $B_2$ and $B_3$. Where $T_s$ denotes a top-down fusion feature from a given feature level $s$ that propagates coarse semantic information toward finer resolutions, whereas $B_s$ denotes a bottom-up fusion feature that returns fine spatial information toward coarser resolutions. The graph operates on $F'_1$, $F'_2$, $F'_3$, and $F'_4$ after Metadata-FiLM conditioning, while each fusion node retains normalized learnable weighting for its incoming branches.

Unlike the original BiFPN, our adaptation does not replace the decoder's original inputs with the fused features. Instead, selected fusion outputs are returned through scale-matched residual projections and added to the corresponding conditioned features:
\begin{equation}
\begin{aligned}
F^{\prime\prime}_1 &= F'_1+\mathcal{R}_1(T_1),\\
F^{\prime\prime}_2 &= F'_2+\mathcal{R}_2(B_2),\\
F^{\prime\prime}_3 &= F'_3+\mathcal{R}_3(B_3),\\
F^{\prime\prime}_4 &= F'_4,
\end{aligned}
\label{eq:bifpn_residual}
\end{equation}
where $\mathcal{R}_s$ denotes the scale-matched residual projection. Thus, the GSDB performs selective bidirectional refinement at the first three levels, while the coarsest feature $F'_4$ preserves its original decoder path. This task-specific design supplements the SAM2-UNet decoder rather than replacing it with a detection-oriented BiFPN neck. The GSDB adds $54,028$ parameters; together with Residual Metadata-FiLM, it adds $71,532$ parameters, corresponding to $0.033\%$ of the reported backbone configuration.

\section{Experiments}
\subsection{Dataset}

\hl{We used a subset of the FETUS 2026 Challenge dataset} \cite{Songxiong2025FOCUS}, \hl{a multi-center, multi-device fetal echocardiography dataset. Specifically, we used $893$ B-mode images ($625/89/179$ for training, validation, and testing, respectively). The images corresponded to four standard fetal heart views: the four-chamber view (4CHV), left ventricular outflow tract (LVOT), right ventricular outflow tract (RVOT), and three-vessel-trachea view (3VTV). We obtained ethical approval for research involving secondary data under approval no. ER-LRR-11000211520260102175518.} The annotations include $14$ pixel-wise masks corresponding to ascending aorta (AAo), aortic transverse arch (ATA), descending aorta (DAo), left atrium (LA), left pulmonary artery (LPA), left ventricle (LV), main pulmonary artery (MPA), right atrium (RA), right pulmonary artery (RPA), right ventricle (RV), superior vena cava (SVC), thoracic cavity (ThC), trachea (Tr), and the heart as a whole.

\hl{We isotropically downsampled all input images from $512\times512$ to $352\times352$ using bilinear interpolation, without cropping or padding, and resized the corresponding segmentation masks using nearest-neighbor interpolation.}

\subsection{Implementation Details}
We compared \method{} with five methods as part of our state-of-the-art comparison: De-LightSAM \cite{xu2024delightsam}, BUSSAM \cite{tu2024bussam}, EchoONE \cite{hu2025echoone}, SAMCarries \cite{keuth2024samcarries} , and SAM2-UNet. The methods were trained for $100$ epochs with batch size $2$ using AdamW \cite{loshchilov2019}, learning rate $5\times10^{-4}$, weight decay $10^{-4}$, and cosine decay to $5\times10^{-6}$. The SAM2/Hiera-L encoder is initialized from the project-supplied checkpoint. Inference uses a $0.5$ threshold without test-time augmentation, calibration, or post-processing. For context evaluation, GT View uses the annotated standard-view label, Auto-Hard uses the argmax prediction of the frozen ResNet-18 classifier, and Auto-Soft uses its four-class probability vector. The same segmentation checkpoint is used across all three context modes. \hl{For component ablation, we compared the baseline, baseline + RMF, baseline + GSDB, and the complete model under the same experimental protocol.}

\section{Results}
As in Table~\ref{tab:sota}, the results from the state-of-the-art comparison show that SAM2-UNet achieved the strongest performance among the evaluated methods, reaching a Dice of $0.7908$ and IoU of $0.6616$. Seconded by SAMCarries, which achieved a Dice of $0.7498$ and IoU of $0.6048$.

\begin{table}[!h]
\caption{Comparison of state-of-the-art methods. Bold represents the best performance.}
\label{tab:sota}
\centering
\footnotesize
\setlength{\tabcolsep}{10.0pt}
\begin{tabular}{lcc}
\toprule
Method & Dice & IoU \\
\midrule
De-LightSAM \cite{xu2024delightsam} & $0.5784$ & $0.4312$ \\
BUSSAM \cite{tu2024bussam} & $0.6711$ & $0.5316$ \\
EchoONE \cite{hu2025echoone} & $0.7152$ & $0.5946$ \\
SAMCarries \cite{keuth2024samcarries} & $0.7498$ & $0.6048$ \\
SAM2-UNet \cite{xiong2026sam2unet}& $\textbf{0.7908}$ & $\textbf{0.6616}$ \\
\bottomrule
\end{tabular}
\end{table}

\subsection {\hl{Component Ablation}}

Table~\ref{tab:ablation} {shows the contribution of the proposed components. RMF increased the fixed-test Dice from $0.7908$ to $0.8135$, while GSDB alone reached $0.7998$. Combining both components achieved the highest fixed-test Dice of $0.8214$. Figure~\ref{fig:ablation_gradcam} shows the corresponding differences in model activation between the baseline and \method{}.

\begin{table}[!h]
\caption{Ablation results. The plus sign indicates that the specific component is being added to the baseline.}
\label{tab:ablation}
\centering
\footnotesize
\setlength{\tabcolsep}{10pt}
\begin{tabular}{lcc}
\toprule
Configuration & Dice & IoU \\
\midrule
Baseline
& $0.7908$
& $0.6616$ \\

\quad + RMF
& $0.8135$
& $0.6910$ \\

\quad + GSDB
& $0.7998$
& $0.6734$ \\

\quad + Both components (RMF + GSDB)
& $\boldsymbol{0.8214}$
& $\boldsymbol{0.7021}$ \\
\bottomrule
\end{tabular}
\end{table}

\begin{figure}[!h]
    \centering
    \includegraphics[width=\columnwidth]{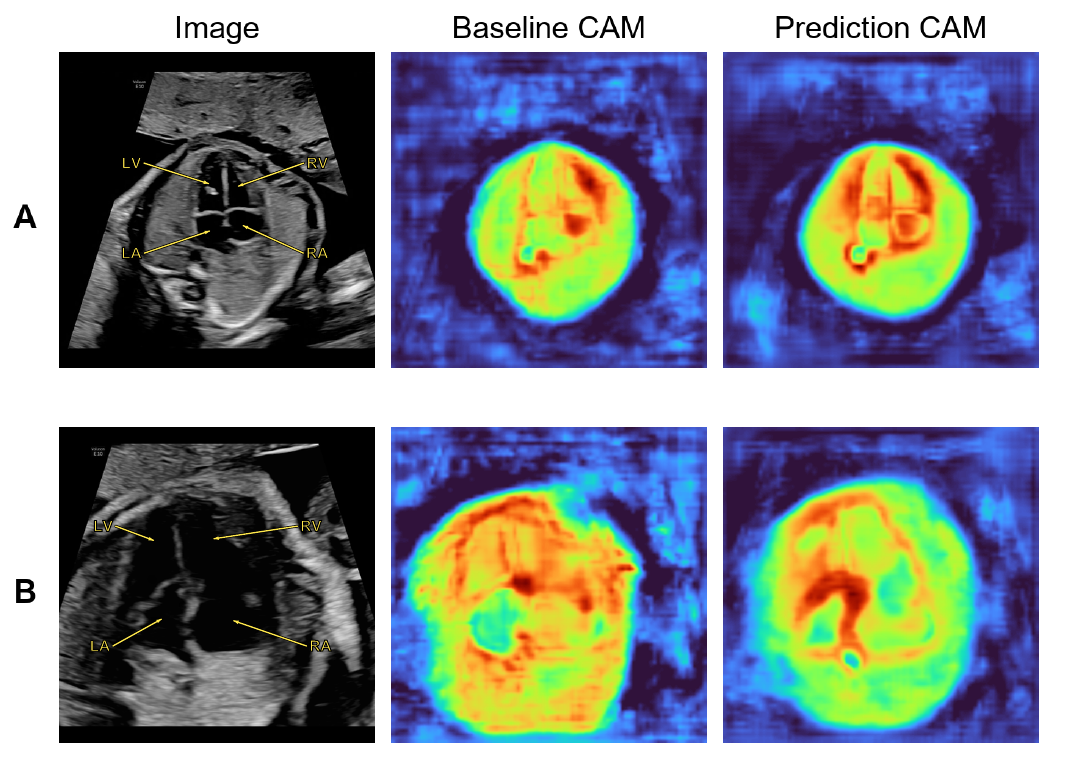}
    \caption{Grad-CAM$++$ comparison between the baseline and \method{} for a representative high-performing example in row A (ID: $0823$) and a lower-performing example in row B (ID: $0525$). Warmer colors (red and yellow) denote stronger model activation, and cooler colors (blue) denote weaker activation.}
    \label{fig:ablation_gradcam}
\end{figure}

\subsection{Overall Comparison and Benefit of View Context}
We established SAM2-UNet as our baseline and examined our method with three context modes: GT (Ground Truth) View, Auto-Hard, and Auto-Soft. The \method{} weights are held fixed, so the differences among the three modes arise only from the supplied view context rather than the retraining weights. Table~\ref{tab:small_comparison} summarizes the results, where the baseline achieved a Dice of $0.7908$ and IoU of $0.6616$, \method{} reached a Dice of $0.8131$ and IoU of $0.6900$ under Auto-Hard mode; a Dice of $0.8214$ and IoU of $0.7021$ under GT View mode; and a Dice of $0.8065$ and IoU of $0.6815$ under Auto-Soft mode. These results show that view context improves segmentation performance, retaining a substantial part of the benefit available under accurate view information. 

\begin{table}[!h]
\centering
\footnotesize
\setlength{\tabcolsep}{8pt}
\caption{Comparison of segmentation performance under three context settings: Auto-Soft, Auto-Hard, and GT View.}
\label{tab:small_comparison}
\begin{tabular}{lcc}
\toprule
Method & Dice & IoU \\
\midrule
Baseline & $0.7908$ & $0.6616$ \\
\method{} (Auto-Soft) & $0.8065$ & $0.6815$ \\
\method{} (Auto-Hard) & $0.8131$ & $0.6900$ \\
\method{} (GT View) & $\mathbf{0.8214}$ & $\mathbf{0.7021}$ \\
\bottomrule
\end{tabular}
\end{table}

As shown in Table \ref{tab:context}, the effect of the view context varied across standard views. Compared with the baseline, GT View increased the Dice Score from $0.8609$ to $0.8683$ for the 4CHV view, from $0.8337$ to $0.8495$ for the LVOT view, and from $0.7725$ to $0.8113$ for the 3VTV view, with the 3VTV view showing the largest improvement. In contrast, the performance on the RVOT view decreased from $0.8252$ to $0.8155$, indicating that the benefit of view conditioning was not uniform across views.

\begin{table}[!h]
\caption{Dice comparison under different view context settings.}
\label{tab:context}
\centering
\footnotesize
\setlength{\tabcolsep}{10.0pt}
\begin{tabular}{lcccc}
\toprule
View & \shortstack{Baseline} & \shortstack{GT View} & \shortstack{Auto-Hard} & \shortstack{Auto-Soft} \\
\midrule
4CHV & $0.8609$ & ${0.8683}$ & ${0.8683}$ & $0.8682$ \\
LVOT & $0.8337 $& ${0.8495}$ & $0.8444$ & $0.8423$ \\
RVOT & ${0.8252}$ & $0.8155$ & $0.8074$ & $0.8083$ \\
3VTV & $0.7725$ & ${0.8113}$ & $0.8041$ & $0.7998$ \\
\bottomrule
\end{tabular}
\end{table}

\begin{figure*}[!t]
  \centering
  \includegraphics[width=\textwidth]{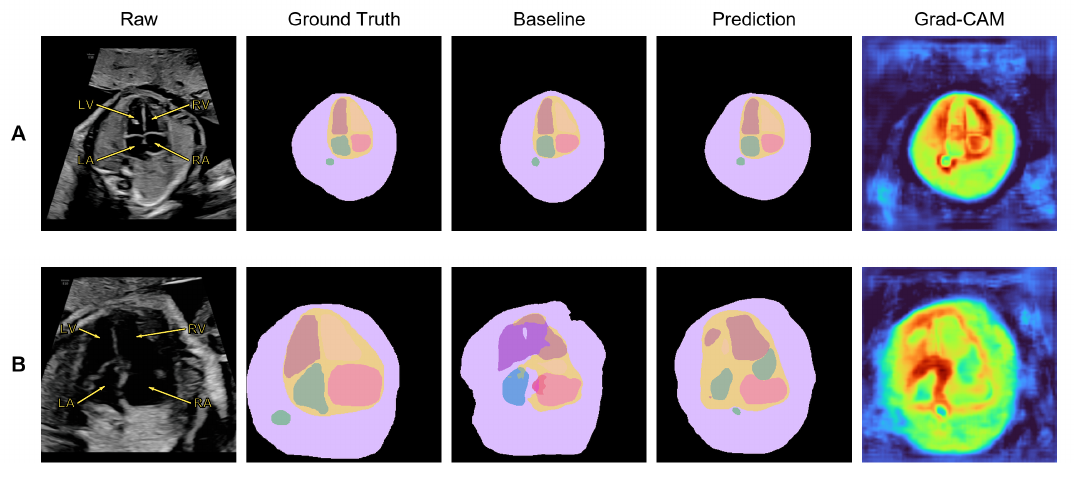}
  \caption{Qualitative comparison from \method{} under GT View context mode. Rows A (ID: $0823$) and B (ID: $0525$) show a high-performing and a difficult case, respectively. From left to right: raw image, ground truth, baseline, prediction, and prediction's Grad-CAM$++$. Warmer colors (red and yellow) denote stronger model activation, and cooler colors (blue) denote weaker activation.}
  \label{fig:qualcam}
\end{figure*}

\begin{figure}[!t]
    \centering
    \includegraphics[width=\columnwidth]{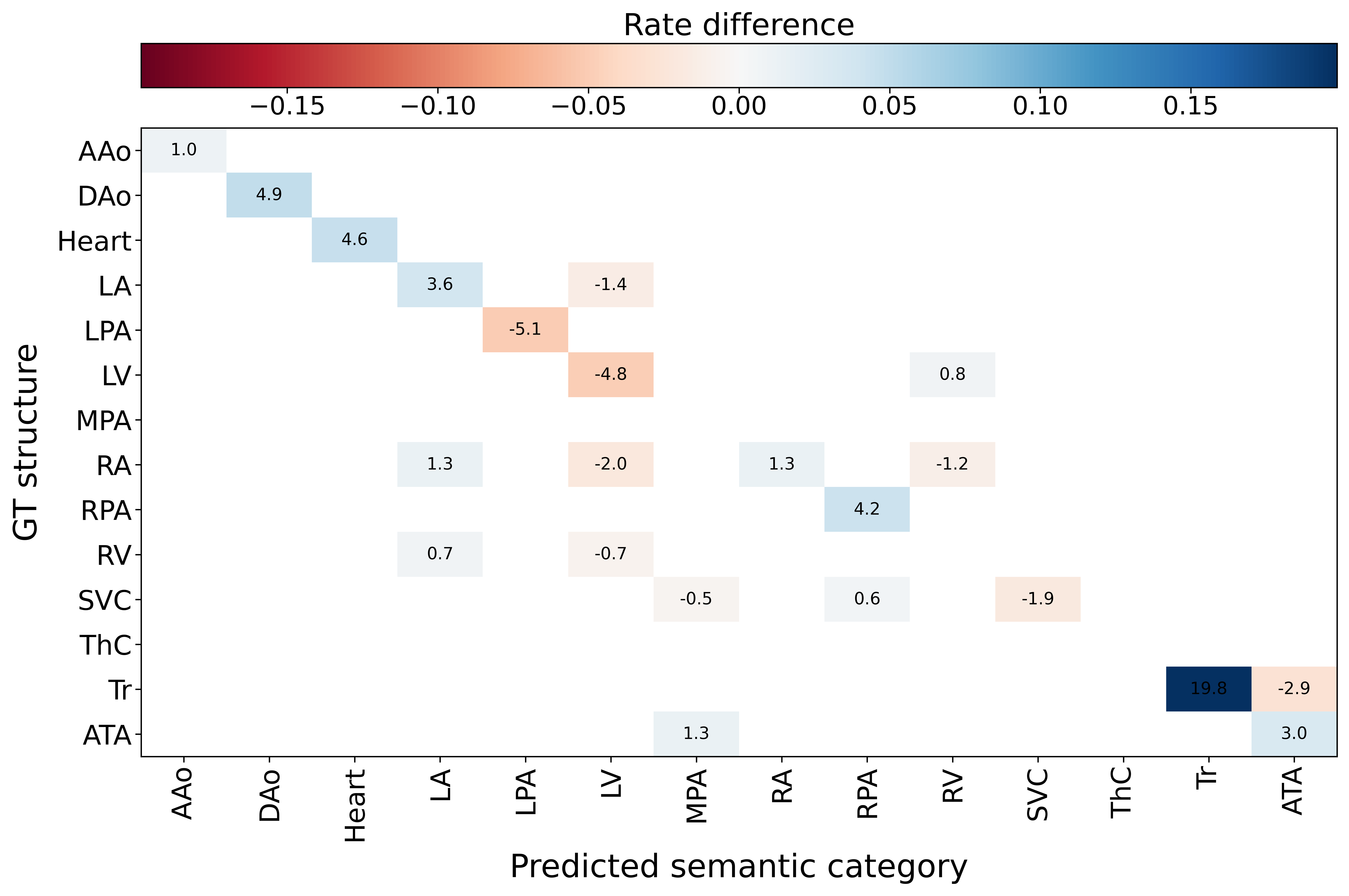}
    \caption{Row-normalized confusion-rate difference for \method{} under GT View context mode relative to the baseline. Cooler color (blue) and warmer color (red) denote increment and decrement in the row-normalized confusion rate relative to the baseline. MPA and ThC reflect no improvement, not deterioration, in performance relative to the baseline.}
    \label{fig:confusion} 
\end{figure}

\subsection{Qualitative and Confusion Analysis}
\hl{Based on GT View Dice quartiles, 45/179 cases (25.1\%) were classified as high-performing ($\mathrm{Dice}\geq0.8870$) and 45/179 (25.1\%) as challenging ($\mathrm{Dice}\leq0.8016$).} Figure~\ref{fig:qualcam} shows the qualitative results of two examples yielded from \method{} under the GT View context mode, a high-performing case (Figure~\ref{fig:qualcam}-A) corresponding to patient ID $0823$, and a challenging case (Figure~\ref{fig:qualcam}-B) corresponding to patient ID $0525$. The high-performing case shows recovery of selected small structures while preserving major cardiac regions, whereas the challenging case retains errors indicating continued reliance on local image evidence. At the anatomical-structure level, the row-normalized confusion-rate difference in Figure~\ref{fig:confusion} shows that \method{} under GT View context mode most strongly improves the correct prediction rate of Tr by $+19.8\%$, with further gains for DAo ($+4.9$), heart ($+4.6$), RPA ($+4.2$), LA ($+3.6$), and ATA ($+3.0$). In contrast, LPA ($-5.1$) and LV ($-4.8$) decline, highlighting structure-specific benefits and trade-offs of view conditioning.

\section{Discussion}
Our results report that view identity (as incorporated under the GT View context mode) can serve as a useful anatomical prior for shared multi-view fetal cardiac segmentation. View identity encodes which structures should be visible and how their spatial relationships change across standard views, thereby reducing the burden of jointly recognizing the view and delineating its anatomy. The largest per-view improvement was observed for 3VTV, while RVOT showed a decrement, indicating that the benefit of view conditioning was not uniform across standard views. \hl{The RVOT decrement persisted even under GT View conditioning} (Table~\ref{tab:context}), \hl{indicating that it cannot be explained solely by view-classification errors. This suggests that variability in RVOT acquisition angle and anatomical appearance may reduce the consistency between the global view prior and local image evidence.}

These findings further show that the usefulness of view conditioning is not limited to the GT View setting. The context-mode comparison shows that much of this benefit can be retained even when annotated view metadata is unavailable at inference.

The ablation results identify Metadata-FiLM as the principal source of improvement, while selective fusion provides complementary refinement after view modulation. One likely explanation is that Metadata-FiLM injects the view prior directly into multiple hierarchical feature levels, allowing the model to adjust feature emphasis before decoding. In contrast, GSDB mainly combines information from different feature scales after view conditioning, which may explain its smaller standalone gain but complementary benefit when combined with Metadata-FiLM.

\hl{Despite its effectiveness, we acknowledge two major limitations. First, }\method{}\hl{ has been validated on a single and small dataset, which limits its robustness and generalization. Second, the performance gains are not uniform across views and anatomical structures, with a decrease in performance for RVOT at the view level (Table~}\ref{tab:context}\hl{) and for LPA and LV at the structure level, as shown in the confusion-rate difference analysis (Figure~}\ref{fig:confusion}\hl{). Future work could address these challenging cases through uncertainty-aware conditioning and hard-example training, allowing the model to rely less on the global view prior when local image evidence is inconsistent. Further external multi-center validation will be important to confirm robustness across different scanners, operators, and acquisition settings.}
\section{Conclusion}
We introduced \method{}, comprising the Metadata-FiLM (RMF) component, based on Feature-wise Linear Modulation, which injects a four-way view prior into hierarchical features via zero-initialized residual modulation, and the Global Selective Dual-Path BiFPN (GSDB) component, which fuses multiscale, selective hierarchical features. On \hl{the FETUS 2026 Challenge subset used in this study}, \method{} achieved a Dice Score of $0.8214$, reflecting an improvement of $3\%$ over the baseline, which achieved a Dice Score of $0.7908$. The ablation identified RMF as the principal source of gain and selective fusion as a complementary refinement, supporting our hypothesis that explicit standard-view identity can serve as a lightweight anatomical prior, guiding hierarchical feature modulation before multiscale fusion to improve shared multi-view fetal cardiac segmentation. Our code is available at: \textcolor{blue}
{\url{https://github.com/zzq470/VC-SAM2-UNet}}


\FloatBarrier
\bibliographystyle{IEEEtran}
\bibliography{references}

\end{document}